\documentclass[11pt,a4paper]{article}
\usepackage[utf8]{inputenc}
\usepackage[T1]{fontenc}
\usepackage{lmodern}
\usepackage[margin=2.6cm]{geometry}
\usepackage{amsmath,amssymb,amsthm,mathtools}
\usepackage{booktabs}
\usepackage{enumitem}
\usepackage[colorlinks=true,linkcolor=blue,citecolor=blue,urlcolor=blue]{hyperref}

\newtheorem{theorem}{Theorem}
\newtheorem{lemma}{Lemma}
\newtheorem{proposition}{Proposition}

\theoremstyle{definition}
\newtheorem{definition}{Definition}
\newtheorem{example}{Example}
\theoremstyle{remark}
\newtheorem{remark}{Remark}

\newcommand{\R}{\mathbb{R}}
\newcommand{\Lam}{\Lambda}
\newcommand{\rank}{\operatorname{rank}}
\newcommand{\Ker}{\operatorname{Ker}}
\newcommand{\nul}{\nu}
\newcommand{\Sol}{\mathcal{S}}
\newcommand{\T}{\mathsf{T}}
\newcommand{\km}[9]{\begin{pmatrix} #1 & #2 & #3\\ #4 & #5 & #6\\ #7 & #8 & #9\end{pmatrix}}

\title{Steerable convolution kernels for a single linear operator:\\
an elementary linear-algebraic account}
\author{Viacheslav Dudar\thanks{The work was carried out at the Faculty of Computer Science and
Cybernetics, Taras Shevchenko National University of Kyiv.}\\[0.5ex]
{\normalsize\texttt{newyearskiing2013@gmail.com}}
\and
Vladimir Semenov\thanks{Faculty of Computer Science and Cybernetics, Taras Shevchenko
National University of Kyiv.}\\[0.5ex]
{\normalsize\texttt{semenov.volodya@knu.ua}}}
\date{}

\begin{document}
\maketitle

\begin{abstract}
Let a linear operator $A$ act on image patches, and let a family of convolution kernels
be applied to a patch. We ask when the vector of kernel responses on the transformed
patch is a fixed linear function, with matrix $\Lam$, of the responses on the original
patch, for every patch. We describe all matrices $\Lam$ that can occur for a given $A$,
and for each of them the linear space of kernel families that realise it. The admissible
$\Lam$ are exactly the matrices of restrictions of $A$ to its invariant subspaces; their
Jordan structures are characterised by a simple block-counting criterion; every
admissible $\Lam$ is, up to a change of basis, a direct sum of companion matrices
of powers of the irreducible factors of the minimal polynomial of $A$; and for these
building blocks the kernel families are given explicitly by Krylov chains. Only elementary
linear algebra is used, and $A$ is not assumed to be invertible, diagonalisable, or part
of a group. The criterion on Jordan structures is a classical fact about invariant
subspaces, and for finite groups of lattice symmetries the resulting kernels coincide
with those of steerable CNNs; the purpose of this note is a short self-contained
derivation together with worked examples (flips and rotations of $3\times3$ patches,
their combination, and a hexagonal neighbourhood). The note is an English account
of results from the first author's thesis.
\end{abstract}

\section{Introduction}

Convolutional layers commute with translations, but an ordinary convolutional network
gives no guarantee on how its output changes when the input image is rotated or
reflected. Group equivariant networks \cite{CohenWelling16} and steerable CNNs
\cite{CohenWelling17,WeilerCesa19} build such guarantees into the architecture. A basic
ingredient of these constructions is a family of kernels whose responses transform in a
prescribed linear way when the input is transformed.

\paragraph{A motivating example.}
Consider the Sobel kernels \cite{Sobel}
\begin{equation}\label{eq:sobel}
\nabla_x=\km{-1}{0}{1}{-2}{0}{2}{-1}{0}{1},\qquad
\nabla_y=\km{1}{2}{1}{0}{0}{0}{-1}{-2}{-1},
\end{equation}
and let $G_x,G_y$ be the responses of a $3\times 3$ patch to them (the sum of
entrywise products). If the patch is rotated clockwise by $\pi/2$, the new responses
are $(G_y,-G_x)$; if it is reflected in the vertical axis, they are $(-G_x,G_y)$. So the pair
$(G_x,G_y)$ behaves as a vector in the plane. The same is true for the two-parameter
family
\begin{equation}\label{eq:gensobel}
g_x=\km{-a}{0}{a}{-b}{0}{b}{-a}{0}{a},\qquad
g_y=\km{a}{b}{a}{0}{0}{0}{-a}{-b}{-a},
\end{equation}
and this is the most general pair of $3\times3$ kernels with this behaviour
(Section~\ref{sec:examples}). The parameters $a,b$ can be learned, while the
transformation law of the output holds for all their values.

\paragraph{The question.}
Fix a linear operator $A$ acting on patches. Which linear transformation laws
(matrices $\Lam$) can the responses of a kernel family have under $A$, and what are
the kernel families for each law? We answer this for one arbitrary operator.

\paragraph{Summary of results.}
Let $x\in\R^n$ be a flattened patch, $A\in\R^{n\times n}$, and let the rows of
$S\in\R^{m\times n}$ be $m$ linearly independent kernels. The responses transform by
$\Lam\in\R^{m\times m}$ exactly when $SA=\Lam S$.
\begin{itemize}[leftmargin=*]
\item The matrices $\Lam$ that occur are exactly the matrices of restrictions of $A$ to
its invariant subspaces (Theorem~\ref{thm:restr}). For $m=1$ these are the eigenvalues
of $A$, for $m=n$ the matrices similar to $A$.
\item $\Lam$ occurs if and only if, for every eigenvalue and every $i$, $\Lam$ has at most
as many Jordan blocks of size at least $i$ as $A$ (Theorem~\ref{thm:jordan}).
\item Every such $\Lam$ is similar to a direct sum of \emph{basic} matrices: companion
matrices $C(p^k)$, where $p$ is an irreducible factor of the minimal polynomial of
$A$ and $k$ does not exceed its multiplicity. For $\Lam=C(p^k)$ all kernel families are
Krylov chains started in $\Ker p^k(A^\T)$ (Theorem~\ref{thm:krylov},
Algorithm in Section~\ref{sec:algorithm}).
\item For several operators at once the tuples $(\Lam_1,\dots,\Lam_l)$ inherit all
polynomial relations of $(A_1,\dots,A_l)$ (Proposition~\ref{prop:relations}); for
operators generating a finite group this reduces the problem to the decomposition
of the patch representation into irreducibles.
\end{itemize}

\paragraph{Relation to known results.}
We want to be explicit about what is and is not new. The criterion of
Theorem~\ref{thm:jordan} is a classical fact on the Jordan structure of restrictions of
a linear map to invariant subspaces (see \cite[Ch.~4]{GLR}; in module-theoretic language,
on types of submodules of finite-length modules over a principal ideal domain, see
\cite[Ch.~II]{Macdonald}). Theorem~\ref{thm:krylov} is the usual description of cyclic
subspaces. For operators that generate a finite or compact group, the kernel
constraint has been solved in full generality in the steerable CNN literature
\cite{CohenWelling17,WeilerCesa19,LangWeiler21,CesaLangWeiler22}, and numerically
for arbitrary matrix groups in \cite{Finzi21}. What this note offers is a short,
self-contained derivation in the language of matrices only, for a single operator with
no assumptions on it, with explicit small examples. It is an English account of
Chapter~4 of the first author's thesis \cite{DudarThesis} and of the article \cite{DS20b}
(both in Ukrainian); the proofs have been shortened in places.

\section{Problem statement}\label{sec:problem}

Let $x\in\R^n$ be a $k\times k$ image patch written as a vector, $n=k^2$ (any other
finite neighbourhood can be used, see Section~\ref{sec:hex}). Let $A\in\R^{n\times n}$
be a linear operator on patches, and let $s_1,\dots,s_m\in\R^n$ be kernels. The response
of the patch $x$ to the kernel $s_i$ is $s_i^\T x$. We look for kernels such that the
responses on the transformed patch are fixed linear combinations of the responses on
the original patch: there are numbers $\lambda_{ij}$ with
\begin{equation}\label{eq:system}
s_i^\T A x=\sum_{j=1}^m\lambda_{ij}\,s_j^\T x\qquad\text{for all }x\in\R^n,\ i=1,\dots,m.
\end{equation}
With $\Lam=(\lambda_{ij})\in\R^{m\times m}$ and $S\in\R^{m\times n}$ the matrix with rows
$s_i^\T$, \eqref{eq:system} reads $SAx=\Lam Sx$ for all $x$, that is,
\begin{equation}\label{eq:left}
SA=\Lam S.
\end{equation}
We require the rows of $S$ to be linearly independent. If one kernel is a linear
combination of the others, so is its response, and in a network this is obtained by a
subsequent $1\times1$ convolution. Without this requirement every matrix
$\Lam$ would be admissible (take $S=0$), and the admissible set would say nothing
about $A$.

\begin{definition}\label{def:left}
A matrix $\Lam\in\R^{m\times m}$ is a \emph{left reduced matrix} of $A\in\R^{n\times n}$ if
there is $S\in\R^{m\times n}$ with $\rank S=m$ and $SA=\Lam S$.
\end{definition}

\begin{definition}\label{def:right}
A matrix $\Lam\in\R^{m\times m}$ is a \emph{right reduced matrix} of $A\in\R^{n\times n}$ if
there is $S\in\R^{n\times m}$ with $\rank S=m$ and
\begin{equation}\label{eq:right}
AS=S\Lam.
\end{equation}
\end{definition}

In representation-theoretic terms $S$ is an intertwiner between $A$ and $\Lam$, with the
additional rank condition. We call $\Lam$ the \emph{type} of the kernel family $S$.

\begin{remark}[From patches to feature maps]\label{rem:fields}
Let $g$ be a symmetry of the pixel lattice fixing the origin, let $T_g$ be the
corresponding transformation of images, $(T_gI)(q)=I(g^{-1}q)$, and let $P_q I\in\R^n$ be
the patch of $I$ centred at $q$. If the patch shape is invariant under $g$, then
$P_{gq}(T_gI)=A\,P_q(I)$ for all $q$, where $A$ is the action of $g$ on a single patch.
Hence for the response maps $y_I(q)=S\,P_qI\in\R^m$ equation \eqref{eq:left} gives
\[
y_{T_gI}(gq)=\Lam\,y_I(q)\qquad\text{for all pixels }q .
\]
The $m$ response maps therefore form a feature field that is moved by $g$ and whose
values are mixed by $\Lam$: for $\Lam=[1]$ a scalar field, for the Sobel pair a vector
field. This is the sense in which the family $S$ is steerable \cite{FreemanAdelson}.
\end{remark}

\section{Elementary properties}\label{sec:elementary}

\begin{lemma}\label{lem:transpose}
$\Lam$ is a left (right) reduced matrix of $A$ if and only if $\Lam^\T$ is a right (left)
reduced matrix of $A^\T$.
\end{lemma}
\begin{proof}
Transposing $SA=\Lam S$ gives $A^\T S^\T=S^\T\Lam^\T$, and $\rank S^\T=\rank S$.
The converse and the second statement are obtained in the same way.
\end{proof}

\begin{lemma}\label{lem:similar}
Let $\Lam$ be a right reduced matrix of $A$ with $AS=S\Lam$, $\rank S=m$.
\begin{enumerate}[label=(\alph*)]
\item For every nonsingular $G\in\R^{m\times m}$ the matrix $G^{-1}\Lam G$ is right
reduced, with $A(SG)=(SG)(G^{-1}\Lam G)$.
\item For every nonsingular $H\in\R^{n\times n}$ the matrix $\Lam$ is a right reduced
matrix of $HAH^{-1}$, with $(HAH^{-1})(HS)=(HS)\Lam$.
\end{enumerate}
The same holds for left reduced matrices.
\end{lemma}
\begin{proof}
(a) $ASG=S\Lam G=SG\,(G^{-1}\Lam G)$ and $\rank(SG)=\rank S=m$.
(b) $HAH^{-1}HS=HAS=HS\Lam$ and $\rank(HS)=m$. The left versions are identical.
\end{proof}

So the sets of reduced matrices are unions of similarity classes, and they depend
only on the similarity class of $A$. Changing $\Lam$ within its class corresponds to
applying an invertible linear map to the vector of responses.

\begin{lemma}\label{lem:lamT}
If $\Lam$ is right (left) reduced, then so is $\Lam^\T$.
\end{lemma}
\begin{proof}
Every square matrix is similar to its transpose \cite[Thm.~3.2.3.1]{HornJohnson}; apply
Lemma~\ref{lem:similar}(a).
\end{proof}

\begin{lemma}\label{lem:leftright}
The set of left reduced matrices of $A$ coincides with the set of right reduced
matrices of $A$.
\end{lemma}
\begin{proof}
Let $\Lam$ be left reduced, $SA=\Lam S$, $\rank S=m$. Choose a nonsingular $G$
with $A=G^{-1}A^\T G$. Then $SG^{-1}A^\T G=\Lam S$, hence
$(SG^{-1})A^\T=\Lam(SG^{-1})$, and after transposition
$A(SG^{-1})^\T=(SG^{-1})^\T\Lam^\T$. So $\Lam^\T$ is right reduced, and by
Lemma~\ref{lem:lamT} so is $\Lam$. The converse is symmetric.
\end{proof}

\begin{lemma}\label{lem:inverse}
If $A$ is nonsingular, then all its reduced matrices are nonsingular, and $\Lam$ is a left
(right) reduced matrix of $A$ if and only if $\Lam^{-1}$ is a left (right) reduced matrix
of $A^{-1}$, with the same $S$.
\end{lemma}
\begin{proof}
Let $SA=\Lam S$ with $\rank S=m$. Then $m=\rank(SA)=\rank(\Lam S)\le\rank\Lam$, so
$\Lam$ is nonsingular, and $\Lam^{-1}S=SA^{-1}$. The right version is analogous.
\end{proof}

Lemmas \ref{lem:transpose}--\ref{lem:inverse} are summarised in Table~\ref{tab:leftright}:
a cell contains the pairs (reduced matrix, solution $S$) of the operator in that row,
expressed through the left pairs $(\Lam,S_l)$ and the right pairs $(\Lam,S_r)$ of $A$.

\begin{table}[ht]
\centering
\begin{tabular}{lll}
\toprule
Operator & Left pairs & Right pairs\\
\midrule
$A$ & $(\Lam,S_l)$ & $(\Lam,S_r)$\\
$A^\T$ & $(\Lam^\T,S_r^\T)$ & $(\Lam^\T,S_l^\T)$\\
$A^{-1}$ & $(\Lam^{-1},S_l)$ & $(\Lam^{-1},S_r)$\\
$(A^\T)^{-1}$ & $\bigl((\Lam^\T)^{-1},S_r^\T\bigr)$ & $\bigl((\Lam^\T)^{-1},S_l^\T\bigr)$\\
\bottomrule
\end{tabular}
\caption{Relations between left and right reduced matrices and the corresponding
solutions.}\label{tab:leftright}
\end{table}

The kernels we are after are left pairs of $A$, i.e.\ transposed right pairs of $A^\T$.
If $A$ is symmetric nothing has to be done, and if $A$ is orthogonal then $A^\T=A^{-1}$.
Both cases occur below. Since right reduced matrices fit the usual conventions of linear
algebra better, \emph{from now on ``reduced matrix'' means right reduced matrix}, and
we write
\[
\Sol_{A,\Lam}=\{S\in\R^{n\times m}: AS=S\Lam\}.
\]

\begin{lemma}\label{lem:linear}
$\Sol_{A,\Lam}$ is a linear subspace of $\R^{n\times m}$, and
$\Sol_{A,G^{-1}\Lam G}=\Sol_{A,\Lam}\,G$ for nonsingular $G$.
\end{lemma}
\begin{proof}
$AS=S\Lam$ is a homogeneous linear system in the entries of $S$; the second claim is
Lemma~\ref{lem:similar}(a).
\end{proof}

Thus for a fixed type $\Lam$ the kernel families are linearly parametrised, and the
parameters can be trained.

\begin{theorem}\label{thm:restr}
A matrix $\Lam$ is a reduced matrix of $A$ if and only if it is the matrix of the restriction
of $A$ to some $A$-invariant subspace, in some basis of that subspace.
\end{theorem}
\begin{proof}
Let $AS=S\Lam$, $\rank S=m$. Each column of $AS$ is a linear combination of the
columns of $S$, so the column space $V$ of $S$ is $A$-invariant, the columns of $S$
form a basis of $V$, and $\Lam$ is the matrix of $A|_V$ in this basis. Conversely, if
$V$ is invariant and $\Lam$ is the matrix of $A|_V$ in a basis $s_1,\dots,s_m$, then
$S=(s_1|\dots|s_m)$ has rank $m$ and $AS=S\Lam$.
\end{proof}

\begin{lemma}\label{lem:oneclass}
All reduced matrices obtained from one invariant subspace are similar to each other.
\end{lemma}
\begin{proof}
Let $S_1$, $S_2$ be two bases of $V$, $AS_i=S_i\Lam_i$, and $S_2=S_1G$ with $G$
nonsingular. Then $S_1\Lam_1G=AS_1G=AS_2=S_1G\Lam_2$, and since the columns
of $S_1$ are independent, $\Lam_1G=G\Lam_2$.
\end{proof}

The correspondence is not one-to-one: different invariant subspaces may give
the same similarity class.

\begin{remark}
For the left version \eqref{eq:left}, $\Ker S$ is $A$-invariant and $\Lam$ is the matrix
of the map induced by $A$ on the quotient $\R^n/\Ker S$.
\end{remark}

\begin{lemma}\label{lem:extreme}
For $m=1$ the reduced matrices of $A$ are its real eigenvalues, and $\Sol_{A,[\lambda]}$
is the eigenspace of $\lambda$. For $m=n$ the reduced matrices of $A$ are the
matrices similar to $A$.
\end{lemma}
\begin{proof}
For $m=1$ the conditions are $As=\lambda s$, $s\neq0$. For $m=n$ the matrix $S$ is
square and nonsingular, and $\Lam=S^{-1}AS$.
\end{proof}

In this sense reduced matrices generalise eigenvalues, and the matrices $S$ generalise
eigenvectors.

\section{Description of all reduced matrices}\label{sec:jordan}

\begin{lemma}\label{lem:block}
$\Lam\in\R^{m\times m}$ is a reduced matrix of $A$ if and only if there is a nonsingular $G$
with
\begin{equation}\label{eq:block}
G^{-1}AG=\begin{pmatrix}\Lam & P\\ 0 & Q\end{pmatrix}.
\end{equation}
\end{lemma}
\begin{proof}
If $AS=S\Lam$ with $\rank S=m$, complete the columns of $S$ to a basis of $\R^n$ by
$\tilde S\in\R^{n\times(n-m)}$ and put $G=(S|\tilde S)$; expressing the columns of
$A\tilde S$ in this basis gives $P$ and $Q$. Conversely, take the first $m$ columns of
$G$ as $S$.
\end{proof}

\begin{lemma}\label{lem:poly}
Let $AS=S\Lam$ with $\rank S=m$. Then for every polynomial $p$
\begin{equation}\label{eq:poly}
p(A)\,S=S\,p(\Lam).
\end{equation}
Consequently the characteristic polynomial of $\Lam$ divides that of $A$, the minimal
polynomial of $\Lam$ divides that of $A$, and
\[
\nul(p(\Lam))\le\nul(p(A)),\qquad \rank p(\Lam)\le\rank p(A),
\]
where $\nul(M)=\dim\Ker M$.
\end{lemma}
\begin{proof}
$A^jS=S\Lam^j$ by induction, which gives \eqref{eq:poly}. By \eqref{eq:block},
$\chi_A=\chi_\Lam\chi_Q$. If $M_A$ is the minimal polynomial of $A$, then
$0=M_A(A)S=SM_A(\Lam)$, and $M_A(\Lam)=0$ because $S$ is injective; hence the
minimal polynomial of $\Lam$ divides $M_A$. By \eqref{eq:poly}, $S$ maps
$\Ker p(\Lam)$ into $\Ker p(A)$, injectively, which gives the first inequality. Finally
$\rank p(\Lam)=\rank(Sp(\Lam))=\rank(p(A)S)\le\rank p(A)$.
\end{proof}

\begin{lemma}\label{lem:growth}
Let $\Lam$ be a reduced matrix of $A$. Then for every polynomial $p$ and every
integer $i\ge0$
\begin{equation}\label{eq:growth}
\nul\bigl(p^{i+1}(\Lam)\bigr)-\nul\bigl(p^{i}(\Lam)\bigr)\le
\nul\bigl(p^{i+1}(A)\bigr)-\nul\bigl(p^{i}(A)\bigr).
\end{equation}
\end{lemma}
\begin{proof}
Let $AS=S\Lam$, $\rank S=m$. By \eqref{eq:poly}, $S$ maps $\Ker p^{j}(\Lam)$ into
$\Ker p^{j}(A)$ for every $j$, so it induces a linear map
\[
\bar S:\ \Ker p^{i+1}(\Lam)\big/\Ker p^{i}(\Lam)\ \longrightarrow\
\Ker p^{i+1}(A)\big/\Ker p^{i}(A).
\]
This map is injective: if $v\in\Ker p^{i+1}(\Lam)$ and $Sv\in\Ker p^{i}(A)$, then
$S\,p^{i}(\Lam)v=p^{i}(A)Sv=0$, hence $p^{i}(\Lam)v=0$. Comparing dimensions gives
\eqref{eq:growth}.
\end{proof}

\paragraph{Real Jordan form.}
We use the real Jordan form \cite[Sec.~3.4]{HornJohnson}. To a real eigenvalue $\lambda$
correspond blocks
\[
J_k(\lambda)=\begin{pmatrix}
\lambda&1&&\\ &\lambda&\ddots&\\ &&\ddots&1\\ &&&\lambda\end{pmatrix}\in\R^{k\times k},
\]
and to a pair of complex conjugate eigenvalues $a\pm b\mathrm{i}$, $b\ne0$, blocks
\[
J_k(a,b)=\begin{pmatrix}
D&I_2&&\\ &D&\ddots&\\ &&\ddots&I_2\\ &&&D\end{pmatrix}\in\R^{2k\times2k},\qquad
D=\begin{pmatrix}a&b\\-b&a\end{pmatrix}.
\]
In both cases we call $k$ the \emph{size} of the block. A block is \emph{associated} with
the monic irreducible real polynomial $p(t)=t-\lambda$, respectively
$p(t)=t^2-2at+a^2+b^2$. For a matrix $M$, an irreducible $p$ and $i\ge1$ put
\[
N_i^p(M)=\frac{\nul\bigl(p^{i}(M)\bigr)-\nul\bigl(p^{i-1}(M)\bigr)}{\deg p}.
\]
A direct computation on a single block ($\nul(p^i(J))=\deg p\cdot\min(i,k)$ for a
block $J$ of size $k$ associated with $p$, and $p(J)$ is nonsingular for blocks associated
with other polynomials) shows that
\begin{equation}\label{eq:count}
N_i^p(M)=\text{the number of Jordan blocks of $M$ associated with $p$ of size at
least $i$.}
\end{equation}

\begin{theorem}\label{thm:jordan}
Let $A\in\R^{n\times n}$ and $\Lam\in\R^{m\times m}$. Then $\Lam$ is a reduced matrix of
$A$ if and only if for every monic irreducible real polynomial $p$ and every $i\ge1$
\begin{equation}\label{eq:criterion}
N_i^p(\Lam)\le N_i^p(A),
\end{equation}
that is, $\Lam$ has at most as many Jordan blocks associated with $p$ of size at least
$i$ as $A$ has.
\end{theorem}

Spelled out, let $n_k$ and $c_k$ be the numbers of blocks of size exactly $k$
associated with $p$ in the Jordan forms of $A$ and $\Lam$, and let $K_A$, $K_\Lam$ be the
largest such sizes (zero if there are none). Condition \eqref{eq:criterion} says:
(1) every real eigenvalue and every pair of complex eigenvalues of $\Lam$ is one of $A$;
(2) $K_\Lam\le K_A$; and (3)
\begin{equation}\label{eq:chain}
\begin{aligned}
c_1+c_2+\dots+c_{K_A}&\le n_1+n_2+\dots+n_{K_A},\\
c_2+\dots+c_{K_A}&\le n_2+\dots+n_{K_A},\\
&\ \,\vdots\\
c_{K_A}&\le n_{K_A}.
\end{aligned}
\end{equation}
Equivalently: if the block sizes of $A$ and of $\Lam$ associated with $p$ are listed in
non-increasing order, the $j$-th size for $\Lam$ does not exceed the $j$-th size for $A$,
for every $j$. Informally, each Jordan block of $A$ may be dropped or replaced by a
block of the same or smaller size, and nothing else is possible.

\begin{proof}
\emph{Necessity.} Lemma~\ref{lem:growth} with $i-1$ in place of $i$, divided by $\deg p$,
is \eqref{eq:criterion}.

\emph{Sufficiency.} By Lemma~\ref{lem:similar} we may replace $A$ and $\Lam$ by their
real Jordan forms $A_J$ and $\Lam_J$. Fix $p$ and list the sizes of the associated blocks
of $A_J$ as $\alpha_1\ge\alpha_2\ge\dots$ and of $\Lam_J$ as
$\mu_1\ge\mu_2\ge\dots\ge\mu_r$. For each $j\le r$ we have $N^p_{\mu_j}(\Lam)\ge j$,
hence $N^p_{\mu_j}(A)\ge j$ by \eqref{eq:criterion}, so $A_J$ has at least $j$ blocks of
size at least $\mu_j$, i.e.\ $\alpha_j\ge\mu_j$. Assign to the $j$-th block of $\Lam_J$ the
$j$-th block of $A_J$; distinct blocks of $\Lam_J$ get distinct blocks of $A_J$.

Let a block of $A_J$ of size $\alpha$ associated with $p$ occupy the coordinates with
standard basis vectors $e_{t+1},\dots,e_{t+\alpha\deg p}$. From the form of $J_\alpha(\lambda)$
and $J_\alpha(a,b)$ one sees that for $\mu\le\alpha$ the span of the first $\mu\deg p$ of
these vectors is $A_J$-invariant, and that the restriction of $A_J$ to it has, in this
basis, the matrix $J_\mu(\lambda)$, respectively $J_\mu(a,b)$. Do this for every block
of $\Lam_J$ and every $p$, and let $S$ be the matrix whose columns are the selected
standard basis vectors, ordered as the blocks of $\Lam_J$. Then $A_JS=S\Lam_J$, and
$\rank S=m$ because the columns are distinct standard basis vectors.
\end{proof}

\begin{example}\label{ex:nilp}
Let $A$ be nilpotent with Jordan blocks of sizes $(3,1)$. Its reduced matrices are, up to
similarity, the nilpotent matrices with block sizes $(1)$, $(2)$, $(3)$, $(1,1)$, $(2,1)$,
$(3,1)$. The sizes $(2,2)$ and $(1,1,1)$ are excluded although they satisfy conditions
(1) and (2): $N_2(\Lam)=2>1=N_2(A)$ in the first case and $N_1(\Lam)=3>2=N_1(A)$
in the second.
\end{example}

\begin{remark}
The number of similarity classes of reduced matrices grows quickly with $n$.
The next section shows that it is enough to study a small set of building blocks.
\end{remark}

\section{Basic reduced matrices and kernel parametrisations}\label{sec:basic}

\begin{lemma}\label{lem:sum}
Let $\Lam=\Lam_1\oplus\dots\oplus\Lam_r$ be a reduced matrix of $A$,
$\Lam_j\in\R^{m_j\times m_j}$. Then every $\Lam_j$ is a reduced matrix of $A$, and
\[
\Sol_{A,\Lam}=\bigl\{(S_1|\dots|S_r): S_j\in\Sol_{A,\Lam_j}\bigr\}.
\]
\end{lemma}
\begin{proof}
Split $S=(S_1|\dots|S_r)$ by columns according to the blocks. The equation $AS=S\Lam$
is equivalent to the $r$ independent equations $AS_j=S_j\Lam_j$, and if the columns
of $S$ are independent, so are those of each $S_j$.
\end{proof}

The converse does not hold: a direct sum of reduced matrices need not be reduced
(for instance $[\lambda]\oplus[\lambda]$ when $\lambda$ is a simple eigenvalue);
admissibility of a sum is decided by Theorem~\ref{thm:jordan}.

For a monic polynomial $f(t)=c_0+c_1t+\dots+c_{m-1}t^{m-1}+t^m$ let
\begin{equation}\label{eq:companion}
C(f)=\begin{pmatrix}
0&0&\dots&0&-c_0\\
1&0&\dots&0&-c_1\\
\vdots&\ddots&\ddots&\vdots&\vdots\\
0&0&\dots&1&-c_{m-1}
\end{pmatrix}
\end{equation}
be its companion matrix. Recall that $J_k(\lambda)$ is similar to $C\bigl((t-\lambda)^k\bigr)$
and $J_k(a,b)$ is similar to $C\bigl((t^2-2at+a^2+b^2)^k\bigr)$, since in each case the
minimal and characteristic polynomials coincide \cite[Sec.~3.3]{HornJohnson}. Passing to
companion matrices treats the linear and the quadratic factors uniformly and leads to
an explicit formula for the kernels.

\begin{definition}\label{def:basic}
Let $M_A=p_1^{n_1}p_2^{n_2}\cdots p_q^{n_q}$ be the factorisation of the minimal
polynomial of $A$ into powers of distinct monic irreducible real polynomials (of degree
one or two). The matrices $C(p_i^{k})$, $1\le i\le q$, $1\le k\le n_i$, are the
\emph{basic reduced matrices} of $A$.
\end{definition}

\begin{lemma}\label{lem:basic}
Every basic reduced matrix of $A$ is a reduced matrix of $A$, and every reduced
matrix of $A$ is similar to a direct sum of basic reduced matrices.
\end{lemma}
\begin{proof}
The exponent $n_i$ is the largest size of a Jordan block of $A$ associated with $p_i$,
so $A$ has a block of size at least $k$ for each $k\le n_i$, and the single block
$C(p_i^k)$ satisfies \eqref{eq:criterion}. Conversely, by Theorem~\ref{thm:jordan} the
Jordan form of a reduced matrix consists of blocks associated with the $p_i$ of sizes
at most $n_i$, and each of them is similar to a basic reduced matrix.
\end{proof}

By Lemmas \ref{lem:linear}, \ref{lem:sum} and \ref{lem:basic}, the kernel families of
any type are obtained from those of the basic types by concatenation and a change of
basis. The basic types are handled by the following theorem.

\begin{theorem}\label{thm:krylov}
Let $A\in\R^{n\times n}$ and let $f$ be a monic polynomial of degree $m$. Then
\begin{equation}\label{eq:krylov}
\Sol_{A,C(f)}=\Bigl\{\bigl(v\,\big|\,Av\,\big|\,\dots\,\big|\,A^{m-1}v\bigr):\ v\in\Ker f(A)\Bigr\}.
\end{equation}
In particular $\dim\Sol_{A,C(f)}=\nul(f(A))$. If $f=p^k$ with $p$ irreducible, the matrix
in \eqref{eq:krylov} has rank $m$ if and only if $v\notin\Ker p^{k-1}(A)$.
\end{theorem}
\begin{proof}
Write $S=(s_1|\dots|s_m)$. By \eqref{eq:companion}, the equation $AS=SC(f)$ is the
system
\[
As_1=s_2,\quad As_2=s_3,\quad\dots,\quad As_{m-1}=s_m,\quad
As_m=-c_0s_1-c_1s_2-\dots-c_{m-1}s_m .
\]
The first $m-1$ equations are equivalent to $s_j=A^{j-1}s_1$, and substituting into the
last one gives $f(A)s_1=0$. This proves \eqref{eq:krylov}; the map $v\mapsto S$ is
linear and injective, which gives the dimension. For the last claim, the columns
$v,Av,\dots,A^{m-1}v$ are dependent if and only if $g(A)v=0$ for some non-zero $g$ of
degree less than $m$. The monic polynomial of least degree annihilating $v$ divides
$p^k$, so it is $p^j$ for some $j\le k$, and it has degree less than $m$ exactly when
$j\le k-1$.
\end{proof}

For a basic reduced matrix $C(p_i^k)$ the subspace $\Ker p_i^{k-1}(A)$ is a proper
subspace of $\Ker p_i^{k}(A)$, so a generic choice of $v$ gives a full-rank family. The
number of free parameters is
\[\nul(p_i^k(A))=\deg p_i\cdot\sum_{j\le k}N_j^{p_i}(A).\]

\subsection{Algorithm}\label{sec:algorithm}

To find the basic types and the kernel families of an operator $A$, i.e.\ the left pairs
$SA=\Lam S$ of Section~\ref{sec:problem}, apply Theorem~\ref{thm:krylov} to $A^\T$ and
transpose (Table~\ref{tab:leftright}):
\begin{enumerate}[leftmargin=*]
\item Compute the minimal polynomial of $A$ (it equals that of $A^\T$) and factor it,
$M_A=p_1^{n_1}\cdots p_q^{n_q}$.
\item For each $i$ and each $1\le k\le n_i$ put $f=p_i^k$, $m=k\deg p_i$, and compute a
basis of $\Ker f(A^\T)$; let it form the columns of a matrix $V$.
\item The kernel families of this type are
\[
s_1=V\alpha,\qquad s_{j+1}=A^\T s_j\quad(j=1,\dots,m-1),
\]
with a free parameter vector $\alpha$. With $S$ the matrix with rows $s_j^\T$ they
satisfy $SA=C(f)^\T S$; that is, the responses transform by $\Lam=C(f)^\T$.
\end{enumerate}

\begin{example}[A non-invertible operator]\label{ex:shift}
Let $A$ be the shift on $\R^n$ with zero fill, $(Ax)_1=0$, $(Ax)_j=x_{j-1}$. It is a single
nilpotent Jordan block, $M_A=t^n$, and the basic reduced matrices are $C(t^k)$,
$k=1,\dots,n$. Here $(A^\T s)_j=s_{j+1}$ and $\Ker (A^\T)^k$ consists of the kernels
supported on the first $k$ pixels. The families of type $C(t^k)^\T$ are
$s_1=(\alpha_1,\dots,\alpha_k,0,\dots,0)$, $s_2=(\alpha_2,\dots,\alpha_k,0,\dots,0)$, \dots,
$s_k=(\alpha_k,0,\dots,0)$, and the responses satisfy $y_j(Ax)=y_{j+1}(x)$ for $j<k$,
$y_k(Ax)=0$. This example is only meant to illustrate the non-diagonalisable case;
see Section~\ref{sec:limits} for its limitations.
\end{example}

\section{Several operators}\label{sec:several}

\begin{definition}
Let $A_1,\dots,A_l\in\R^{n\times n}$. A tuple $(\Lam_1,\dots,\Lam_l)$ of $m\times m$
matrices is \emph{reduced} for $(A_1,\dots,A_l)$ if there is $S\in\R^{n\times m}$ with
$\rank S=m$ and
\begin{equation}\label{eq:several}
A_iS=S\Lam_i,\qquad i=1,\dots,l.
\end{equation}
\end{definition}

As before, a tuple is reduced if and only if the $\Lam_i$ are the matrices, in one common
basis, of the restrictions of the $A_i$ to a common invariant subspace.

\begin{lemma}\label{lem:simsim}
If $(\Lam_1,\dots,\Lam_l)$ is reduced, then so is
$(G^{-1}\Lam_1G,\dots,G^{-1}\Lam_lG)$ for every nonsingular $G$.
\end{lemma}
\begin{proof}
Multiply each equation in \eqref{eq:several} by $G$ on the right.
\end{proof}

\begin{proposition}\label{prop:relations}
Let $(\Lam_1,\dots,\Lam_l)$ be reduced for $(A_1,\dots,A_l)$, and let $P$ be a
polynomial in $l$ non-commuting variables. If $P(A_1,\dots,A_l)=0$, then
$P(\Lam_1,\dots,\Lam_l)=0$.
\end{proposition}
\begin{proof}
From \eqref{eq:several}, $P(A_1,\dots,A_l)S=S\,P(\Lam_1,\dots,\Lam_l)$, and $S$ is
injective.
\end{proof}

A general description of all reduced tuples, analogous to Theorem~\ref{thm:jordan},
is not available, and should not be expected: already the classification of pairs of
matrices up to simultaneous similarity is the standard example of a ``wild'' problem
\cite{BelitskiiSergeichuk}. In practice one fixes candidate types for each operator
separately (direct sums of its basic reduced matrices, so that the sizes agree) and
solves the linear system \eqref{eq:several} for $S$. Note that the canonical forms of the
individual $\Lam_i$ can in general not be attained in one common basis, so for a fixed
form of $\Lam_1$ one has to go through representatives of $\Lam_2$ compatible with
Proposition~\ref{prop:relations}.

\begin{remark}[Finite groups]\label{rem:groups}
If $A_1,\dots,A_l$ generate a finite group $\mathcal G$ of matrices, then by
Proposition~\ref{prop:relations} the assignment $A_i\mapsto\Lam_i$ extends to a
representation of $\mathcal G$, and reduced tuples are exactly the
subrepresentations of the patch representation. By Maschke's theorem every such
subrepresentation is a direct sum of irreducible ones. Hence the role of the basic
reduced matrices is played by the irreducible real representations of $\mathcal G$
that occur in the patch representation, and a direct sum of irreducibles is reduced if
and only if no multiplicity exceeds the multiplicity in the patch representation. This is
the starting point of steerable CNNs \cite{CohenWelling17,WeilerCesa19}; the example in
Section~\ref{sec:d4} is an instance.
\end{remark}

\section{Examples}\label{sec:examples}

Throughout this section a $3\times3$ patch $I=(I_{ij})$ is flattened row by row, and
kernels are displayed as $3\times3$ arrays. All parametrisations below were
re-derived by computer algebra.

\subsection{Reflection}

Let $A_s$ be the reflection in the vertical axis,
\[
A_s\km{I_{11}}{I_{12}}{I_{13}}{I_{21}}{I_{22}}{I_{23}}{I_{31}}{I_{32}}{I_{33}}
=\km{I_{13}}{I_{12}}{I_{11}}{I_{23}}{I_{22}}{I_{21}}{I_{33}}{I_{32}}{I_{31}} .
\]
$A_s$ is a symmetric permutation matrix, $\chi_{A_s}(t)=(t-1)^6(t+1)^3$ up to sign, and
since $A_s^2=I$ the minimal polynomial is $M_{A_s}(t)=(t-1)(t+1)$. The basic reduced
matrices are $[1]$ and $[-1]$, with kernel families
\begin{equation}\label{eq:flipker}
\Lam=[1]:\ \km{d}{e}{d}{f}{g}{f}{h}{i}{h},\qquad\qquad
\Lam=[-1]:\ \km{-a}{0}{a}{-b}{0}{b}{-c}{0}{c},
\end{equation}
the symmetric and the antisymmetric kernels. Responses of the first kind are invariant
under the reflection and those of the second kind change sign, so the latter can
distinguish ``left'' from ``right''. A pair consisting of one antisymmetric and one
symmetric kernel has type $\operatorname{diag}(-1,1)$ and behaves as a plane vector
reflected in the vertical axis. In another basis, with
$G=\bigl(\begin{smallmatrix}1&1\\1&-1\end{smallmatrix}\bigr)$, the same family has type
$G^{-1}\operatorname{diag}(-1,1)\,G=\bigl(\begin{smallmatrix}0&-1\\-1&0\end{smallmatrix}\bigr)$:
the two responses are exchanged and change sign, and the kernels are the sum and
the difference of the kernels in \eqref{eq:flipker}.

\subsection{Rotation by $\pi/2$}

Let $A_R$ be the clockwise rotation by $\pi/2$,
\[
A_R\km{I_{11}}{I_{12}}{I_{13}}{I_{21}}{I_{22}}{I_{23}}{I_{31}}{I_{32}}{I_{33}}
=\km{I_{31}}{I_{21}}{I_{11}}{I_{32}}{I_{22}}{I_{12}}{I_{33}}{I_{23}}{I_{13}} .
\]
$A_R$ is an orthogonal permutation matrix, $A_R^\T$ is the counter-clockwise rotation,
$\chi_{A_R}(t)=(t-1)^3(t+1)^2(t^2+1)^2$ up to sign, and
\[
M_{A_R}(t)=t^4-1=(t-1)(t+1)(t^2+1).
\]
There are three basic reduced matrices, $[1]$, $[-1]$ and $C(t^2+1)$. For the linear
factors the kernel families are the eigenspaces:
\begin{equation}\label{eq:rotker}
\Lam=[1]:\ \km{e}{d}{e}{d}{c}{d}{e}{d}{e},\qquad\qquad
\Lam=[-1]:\ \km{b}{a}{-b}{-a}{0}{-a}{-b}{a}{b}.
\end{equation}
For the factor $t^2+1$, the space $\Ker\bigl((A_R^\T)^2+I\bigr)$ consists of the kernels
that change sign under rotation by $\pi$; it is four-dimensional. Following the algorithm
of Section~\ref{sec:algorithm},
\begin{equation}\label{eq:rotpair}
s_1=\km{f}{g}{h}{-i}{0}{i}{-h}{-g}{-f},\qquad
s_2=A_R^\T s_1=\km{h}{i}{-f}{g}{0}{-g}{f}{-i}{-h},
\end{equation}
and the pair of responses $(y_1,y_2)$ transforms by
\begin{equation}\label{eq:J}
\Lam=C(t^2+1)^\T=\begin{pmatrix}0&1\\-1&0\end{pmatrix},
\end{equation}
i.e.\ $(y_1,y_2)\mapsto(y_2,-y_1)$, a clockwise rotation of the vector $(y_1,y_2)$ by
$\pi/2$. For $f=-1$, $g=0$, $h=1$, $i=2$ the pair \eqref{eq:rotpair} is the Sobel pair
\eqref{eq:sobel}.

\subsection{Rotation and reflection together}\label{sec:d4}

$A_R$ and $A_s$ generate the eight-element group of symmetries of the square. We look
for kernel families that have a basic type with respect to both operators, by solving
$SA_s=\Lam_{\mathrm{sym}}S$, $SA_R=\Lam_{\mathrm{rot}}S$. The results are collected
in Table~\ref{tab:d4}.

\begin{table}[ht]
\centering
\renewcommand{\arraystretch}{1.15}
\begin{tabular}{ccl}
\toprule
$\Lam_{\mathrm{sym}}$ & $\Lam_{\mathrm{rot}}$ & Kernel family\\
\midrule
$[1]$ & $[1]$ & $\km{a}{b}{a}{b}{c}{b}{a}{b}{a}$\\[4.5ex]
$[-1]$ & $[1]$ & only the zero kernel\\[1ex]
$[1]$ & $[-1]$ & $\km{0}{a}{0}{-a}{0}{-a}{0}{a}{0}$\\[4.5ex]
$[-1]$ & $[-1]$ & $\km{a}{0}{-a}{0}{0}{0}{-a}{0}{a}$\\[4.5ex]
$\begin{pmatrix}-1&0\\0&1\end{pmatrix}$ & $\begin{pmatrix}0&1\\-1&0\end{pmatrix}$ &
$\km{-a}{0}{a}{-b}{0}{b}{-a}{0}{a},\ \km{a}{b}{a}{0}{0}{0}{-a}{-b}{-a}$\\[4.5ex]
$\begin{pmatrix}1&0\\0&-1\end{pmatrix}$ & $\begin{pmatrix}0&1\\-1&0\end{pmatrix}$ &
$\km{a}{b}{a}{0}{0}{0}{-a}{-b}{-a},\ \km{a}{0}{-a}{b}{0}{-b}{a}{0}{-a}$\\[4.5ex]
$\pm\begin{pmatrix}1&0\\0&1\end{pmatrix}$ & $\begin{pmatrix}0&1\\-1&0\end{pmatrix}$ &
only the zero kernels\\
\bottomrule
\end{tabular}
\caption{Kernel families of $3\times3$ kernels with basic types under both the reflection
$A_s$ and the rotation $A_R$.}\label{tab:d4}
\end{table}

The fifth row is the generalised Sobel pair \eqref{eq:gensobel}; the sixth row is the same
type written in another basis. The rows with only zero kernels illustrate
Proposition~\ref{prop:relations}: $A_sA_RA_s=A_R^{-1}$, while
$\Lam_{\mathrm{sym}}=\pm I$ would give
$\Lam_{\mathrm{sym}}\Lam_{\mathrm{rot}}\Lam_{\mathrm{sym}}=\Lam_{\mathrm{rot}}\ne\Lam_{\mathrm{rot}}^{-1}$.
In the language of Remark~\ref{rem:groups}, the five types are the five irreducible
representations of the group, and they occur in the nine-dimensional patch
representation with multiplicities $3,0,1,1$ (one-dimensional types, in the order of the
table) and $2$ (two-dimensional type): $3+0+1+1+2\cdot2=9$. The type $([-1],[1])$ does
not occur for $3\times3$ kernels, but it does for $4\times4$ kernels, where its family is
\begin{equation}\label{eq:4x4}
\begin{pmatrix}0&a&-a&0\\-a&0&0&a\\a&0&0&-a\\0&-a&a&0\end{pmatrix}.
\end{equation}

\paragraph{Which image features the types respond to.}
The types can be read as orientation descriptors of features with different symmetry.
The two-dimensional type gives a vector that turns with the image by the same angle;
it describes the orientation of a feature without rotational symmetry, defined up to
$2\pi$. The types $([1],[-1])$ and $([-1],[-1])$ both change sign under rotation by $\pi/2$,
and one of them is even and the other odd under the reflection; this is how the pair
$(\cos2\theta,\sin2\theta)$ behaves, so together they describe the orientation $\theta$ of
a feature with two symmetry axes, such as a line, defined up to $\pi$. Similarly the
types $([1],[1])$ and $([-1],[1])$ behave as $(\cos4\theta,\sin4\theta)$ and describe the
orientation of a feature with four symmetry axes, defined up to $\pi/2$. For example,
the kernels $\frac12\bigl(\begin{smallmatrix}0&1&0\\-1&0&-1\\0&1&0\end{smallmatrix}\bigr)$
and $\frac12\bigl(\begin{smallmatrix}1&0&-1\\0&0&0\\-1&0&1\end{smallmatrix}\bigr)$ give
the responses $(1,0)$, $(0,-1)$, $(-1,0)$, $(0,1)$ on a line through the centre of the patch
drawn vertically, along the anti-diagonal, horizontally and along the main diagonal
(the three line pixels are $1$, the remaining pixels are $0$).
These statements are exact for rotations by multiples of $\pi/2$ and reflections only.

\subsection{Hexagonal pixels}\label{sec:hex}

The approach does not depend on the shape of the neighbourhood. Consider a
hexagonal lattice \cite{HexaConv} and the neighbourhood of seven pixels: the centre,
with index $0$, and its six neighbours, numbered $1,\dots,6$ consecutively around it.
We write a kernel as $(s_0;\,s_1,\dots,s_6)$. Let $A_R$ be the rotation by $\pi/3$,
$(A_Rx)_0=x_0$, $(A_Rx)_1=x_6$, $(A_Rx)_j=x_{j-1}$ for $j=2,\dots,6$, and let $A_s$ be the
reflection in the axis through pixels $1$ and $4$, which fixes pixels $0,1,4$ and
exchanges $2\leftrightarrow6$ and $3\leftrightarrow5$.

For the reflection, $M_{A_s}(t)=(t-1)(t+1)$ and
\[
\Lam=[1]:\ (a;\,b,c,d,e,d,c),\qquad\qquad \Lam=[-1]:\ (0;\,0,a,b,0,-b,-a).
\]
For the rotation, $\chi_{A_R}(t)=(t-1)^2(t+1)(t^2-t+1)(t^2+t+1)$ up to sign and
\[
M_{A_R}(t)=t^6-1=(t-1)(t+1)(t^2-t+1)(t^2+t+1).
\]
The four basic types and their kernel families (rows of $S$ with $SA_R=\Lam S$) are
given in Table~\ref{tab:hex}.

\begin{table}[ht]
\centering
\renewcommand{\arraystretch}{1.25}
\begin{tabular}{cl}
\toprule
$\Lam$ & Kernel family\\
\midrule
$[1]$ & $(a;\,b,b,b,b,b,b)$\\
$[-1]$ & $(0;\,a,-a,a,-a,a,-a)$\\
$C(t^2-t+1)^\T=\begin{pmatrix}0&1\\-1&1\end{pmatrix}$ &
$s_1=(0;\,-a{+}b,\,-a,\,-b,\,a{-}b,\,a,\,b)$\\
 & $s_2=(0;\,-a,\,-b,\,a{-}b,\,a,\,b,\,-a{+}b)$\\[1ex]
$C(t^2+t+1)^\T=\begin{pmatrix}0&1\\-1&-1\end{pmatrix}$ &
$s_1=(0;\,-a{-}b,\,a,\,b,\,-a{-}b,\,a,\,b)$\\
 & $s_2=(0;\,a,\,b,\,-a{-}b,\,a,\,b,\,-a{-}b)$\\
\bottomrule
\end{tabular}
\caption{Basic types and kernel families for the rotation by $\pi/3$ of a seven-pixel
hexagonal neighbourhood.}\label{tab:hex}
\end{table}

The matrix $C(t^2-t+1)$ has eigenvalues $e^{\pm\mathrm{i}\pi/3}$ and is similar to a
rotation by $\pi/3$: the corresponding pair of responses is, in a suitable basis, a
vector that turns with the image. The matrix $C(t^2+t+1)$ has eigenvalues
$e^{\pm2\mathrm{i}\pi/3}$ and is similar to a rotation by $2\pi/3$: the corresponding
vector turns at double speed and describes orientations up to $\pi$. Compared with the
square lattice, the hexagonal lattice resolves these orientations in steps of $\pi/3$
rather than $\pi/2$.

\section{Use in networks}\label{sec:networks}

By Remark~\ref{rem:fields}, the transformation law $\Lam$ of the responses holds if the
\emph{input} of the kernel family is a stack of feature maps each of which is moved
by the symmetry as a scalar field. Feature maps of an ordinary CNN do not have this
property, so the kernel families of this note cannot simply be inserted into an
arbitrary network. They can be placed on top of a group convolutional network
\cite{CohenWelling16} followed by pooling over the group coordinate, whose outputs
are scalar fields for the group in question. The resulting two-stage network (an
equivariant trunk, then one layer of parametrised kernels of the chosen type) has
outputs of the prescribed type for all values of the trainable parameters, exactly for
the lattice symmetries and approximately for other rotations. Typical uses are
outputs that are vector fields (for instance displacement fields between two frames) or
orientations of objects with a known number of symmetry axes.

One application, described in \cite{DS20a,DudarThesis}, is rotation-invariant
classification by canonicalisation: a small group-equivariant network followed by a
pair of kernels of the two-dimensional type and by spatial pooling produces one
vector that turns with the input image; the image is rotated so that this vector points
upwards (with bilinear resampling, as in spatial transformer networks \cite{STN}), and
an ordinary classifier is applied to the result. In the experiment of
\cite{DudarThesis}, with training on upright MNIST digits only and testing on randomly
rotated digits, a plain DenseNet-type network (about $40$k parameters) reached
$41.9\%$ test accuracy, its group-convolutional counterpart (about $49$k parameters)
$83.4\%$, and the canonicalising network (about $29$k parameters) $87.6\%$. These are
single small-scale runs and should be read as a sanity check of the construction, not
as a benchmark. Predicting a pose equivariantly and undoing it before a
non-equivariant network was proposed earlier in \cite{ETN} and was later developed
systematically as learned canonicalisation \cite{Kaba23}.

\section{Discussion and limitations}\label{sec:limits}

\paragraph{Groups.}
For operators generating a finite group, the present approach reproduces the known
description of steerable kernels through irreducible representations
(Remark~\ref{rem:groups}); the general theory for compact groups
\cite{LangWeiler21,CesaLangWeiler22} and the numerical solvers for matrix groups
\cite{Finzi21} go much further, in particular to continuous rotations. The matrix
formulation given here is elementary and convenient for small explicit computations,
but it adds nothing to those results in the group case.

\paragraph{Operators outside groups.}
Theorems \ref{thm:restr}--\ref{thm:krylov} hold for any linear operator, including
non-invertible and non-diagonalisable ones, where Jordan blocks of size larger than one
appear (Examples \ref{ex:nilp} and \ref{ex:shift}). Turning this into network
architectures meets two obstacles that we have not resolved. First, operations such as
blurring or rescaling do not map a finite patch to itself: the transformed patch depends
on pixels outside the original one, so there is no closed operator $A$ on $\R^n$ unless
the operation is truncated, and Remark~\ref{rem:fields} no longer applies. Second, the
construction of Section~\ref{sec:networks} needs an equivariant trunk, which for such
operations is itself a research topic (see, e.g., the semigroup approach to scale
\cite{WorrallWelling19}).

\paragraph{Several operators.}
For several operators that do not generate a finite group we have only the necessary
condition of Proposition~\ref{prop:relations} and the direct solution of the linear system
\eqref{eq:several} for candidate types; no complete description of the reduced tuples is
given, and by the remarks in Section~\ref{sec:several} none of comparable simplicity
should be expected in general.

\paragraph{AI use declaration.}
Generative AI tools were used to assist with translating the Ukrainian source text
\cite{DudarThesis,DS20b} into English, with drafting and formatting this note, with
shortening several proofs, and with re-checking the examples by computer algebra.
The authors have verified all statements, proofs and citations and take full
responsibility for the content.

\end{document}